# A Statistical Human-in-the-Loop Framework for Diagnosing and Addressing Performance Drift of Clinical AI Models

Marianna V. Elia[1,2,3], Harvineet Singh[3], Andrew M. Bishara[2,4], Madeline Holt[4], Siyu Zhou[3], Julian C. Hong[1,2], Jean Feng[1,2]

[1]UCSF – UC Berkeley Joint Program in Computational Precision Health, San Francisco, CA

[2]Bakar Computational Health Sciences Institute, UCSF, San Francisco, CA

[3]Department of Epidemiology and Biostatistics, UCSF, San Francisco, CA

[4]Department of Anesthesia, UCSF, San Francisco, CA

## Abstract

**Background** Clinical artificial intelligence (AI) models can degrade when deployed in new settings. Retraining on deployment data may obscure the underlying causes of degradation and alter model behavior in unaffected patient subgroups. We evaluated a statistical human-in-the-loop framework for diagnosing performance drift and guiding targeted corrections.

**Methods** The framework iterates through three steps: (1) applying a hierarchical hypothesis test to identify affected subgroups, shift types, and associated variables; (2) conducting expert-guided root-cause analysis through data auditing, workflow investigation, and chart review; and (3) implementing targeted corrective actions that preserve prior model behavior when possible. We evaluated the framework in two case studies: prospective silent deployment of a postoperative acute kidney injury (AKI) prediction model and cross-institutional transfer of SHIELD-RT, an acute care prediction model previously evaluated in a randomized trial.

**Results** For the AKI model, iterative investigation identified data extraction errors and misspecified eligibility criteria. Correcting these problems restored performance to retrospective validation benchmarks without modifying the model. For SHIELD-RT, investigation identified unit-conversion errors and missing data attributable to extraction problems. After correction, residual degradation was attributed to cross-institutional differences in care patterns, prompting a hybrid strategy that retained the original model outside the affected subgroup and used a locally trained model within it. This strategy closed the performance gap relative to the original institution’s validation benchmarks.

**Conclusion** Combining detailed statistical diagnostics with clinical and operational expertise supported targeted and interpretable responses to performance degradation in two clinical AI deployment settings. The framework helped distinguish correctable data problems from differences requiring model adaptation and informed whether and where model modification was warranted.

# Background

Clinical artificial intelligence (AI) and machine learning (ML) models have shown promising performance in controlled research settings, but their translation into real-world clinical practice is often challenged by the risk of performance drift, in that their performance can degrade when applied to a new clinical setting. Performance drift in clinical AI models arises primarily from distribution shifts between the training data and the deployment environment, such as those due to differing patient populations, data collection methods, care patterns, and/or time periods.[1,2,3,5]. Patient populations may differ across institutions because of variation in sociodemographic composition or disease prevalence, while clinical practice patterns may vary because of differences in treatment protocols, available resources, or physician preferences. Data collection methods introduce additional risk through variation in electronic health record (EHR) systems, documentation practices, and data extraction pipelines.[8] Even within the same institution, temporal changes in clinical care and documentation practices can lead to meaningful degradation in model performance over time.[4] In practice, the simplest and most common approach is to retrain or fine-tune a model using data from the new environment.[6,7] Retraining and fine-tuning are blunt interventions, in that they alter model behavior globally; this can lead to worse performance in subgroups that were originally unaffected by the distribution shift while obscuring opportunities for more targeted solutions, and more fundamentally, retraining may improve performance temporarily but may hurt a model’s overall generalizability and long-term performance because the model is retrained on often smaller sample sizes and can thus exhibit issues such as catastrophic forgetting.[9,10,11]

Consequently, recent works have urged AI practitioners to diagnose the root cause, which will help identify potentially simpler and/or more effective corrective actions.[12,13,14] For instance, realizing that the root cause is a temporary issue in data processing means one can avoid model fixing altogether, or learning that a drop in performance is constrained within a small subgroup means that one does not necessarily require a global model update. Existing performance diagnostic procedures generally consider three types of explanations. One approach is to flag which variables shifted. However, most methods tend to flag too many and sometimes even all variables, which provides limited support when deciding what variables to prioritize for manual investigation and, more importantly, unlikely to be true: not all variables have equal influence on model performance.[17] Another approach is to quantify the effect of different types of shifts, where the typical breakdown is between covariate shifts that represent shifts in the input features (e.g., due to patient case mix) versus outcome shifts that represent shifts in the relationship between the outcome and the input features (e.g., due to a change in hospital processes). However, this is still a relatively coarse explanation and thus can only recommend blunt model retraining procedures.[15] The third approach, acknowledging that distribution shifts often do not affect model performance uniformly, identifies subgroups with significant performance degradation,[9] but this provides limited insight into the causal mechanism that caused this subgroup-specific degradation.[16]

Recent work has leverages all three approaches within a hierarchical framework to provide more granular and targeted diagnostics.[17] The method, called SHIFT, first identifies the poor-performing subgroup and the importance of each type of shift to the subgroup’s performance decay and then within each type of shift, tests variables or variable groups to find those that are the most likely contributors to the subgroup’s performance decay. By providing a more detailed answer to the question “who experiences large model decay and why?”, the central supposition of SHIFT is that its generated explanations can help clinical AI teams diagnose and address performance shifts in real-world settings.

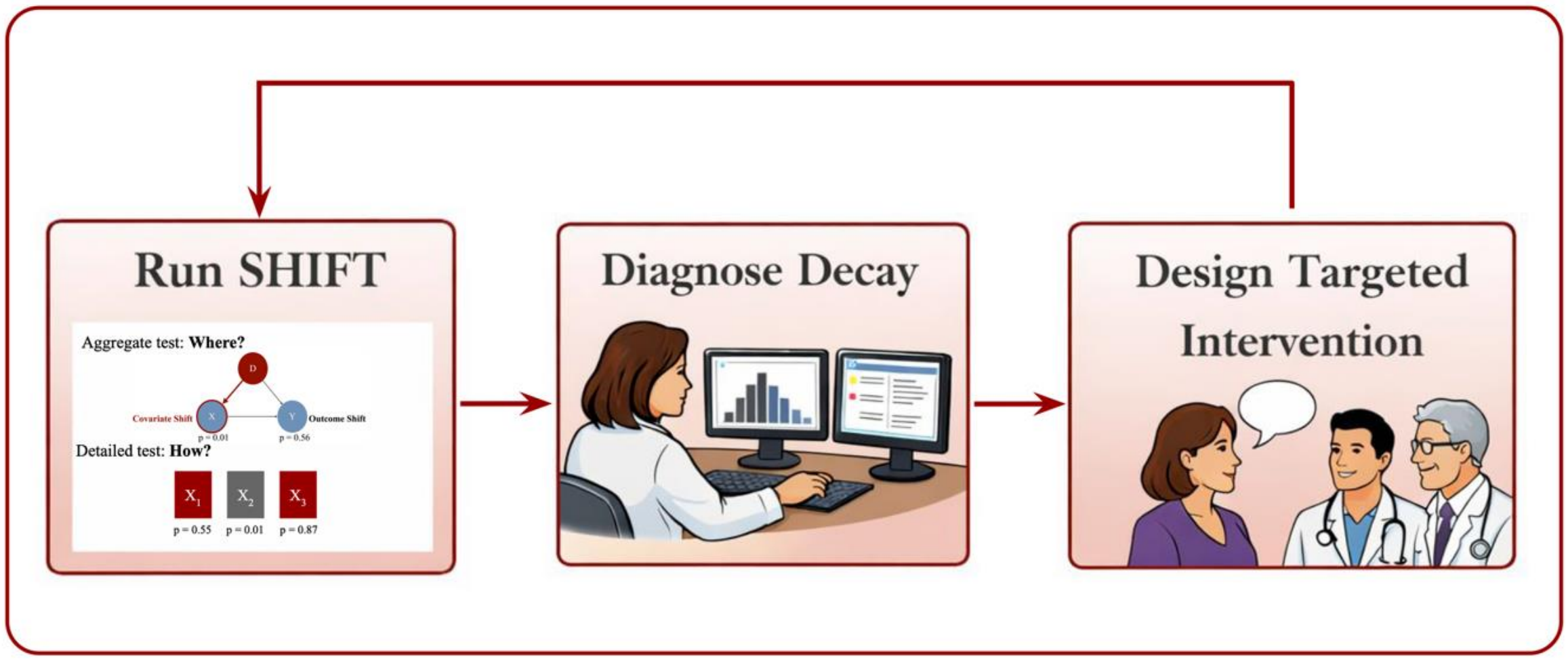

***Figure 1.*** *Iterative SHIFT workflow includes: (1) running SHIFT framework, (2) understanding subgroup-level performance decay by comparing flagged feature distributions and analyzing specific patient records, (3) collaboratively designing targeted interventions with clinicians and ML researchers and repeating until performance gap is completely recovered.*

Nevertheless, this hypothesis remains largely untested. In fact, most methods developed for diagnosing AI models have only been tested on hypothetical models, in small/toy datasets, and—most importantly—in isolation from human interaction.[18,19,20,31] In practice, statistical evidence alone is rarely sufficient for a clinical AI team to diagnose the root cause of a model’s performance decay in complex real-world environments like healthcare. Statistical/data-driven methods are ultimately constrained by the completeness of the provided data, so they cannot, for instance, identify variables that are causal if they were not measured in the first place. Instead, the statistical findings should guide human-driven model diagnosis and selection of corrective actions, with input from clinicians, informaticians, and data engineers who understand local practice patterns, data collection workflows, and likely sources of error. This complements other recent works that discuss the importance of human-in-the-loop for other segments of the AI model lifecycle.[21]

In this work, we present a statistical human-in-the-loop framework for diagnosing and correcting model performance degradation. The contribution of this work is a practical workflow for clinical AI teams that comprises three steps: 1) applying SHIFT to systematically identify the subgroup, type(s) of shift, and variables that most likely contributed to performance degradation; 2) conducting root-cause analysis (RCA) by leveraging SHIFT-derived findings to guide chart review, data auditing, and workflow investigation; and 3) designing targeted interventions that address the identified root cause while preserving validated model behavior where possible.

We evaluate this framework in two real-world case studies from distinct clinical settings: a model predicting postoperative acute kidney injury (AKI) undergoing prospective deployment[30], and a radiation therapy acute care prediction model SHIELD-RT that was transferred across institutions after being already been previously validated in a randomized clinical trial.[23,24] Together, these case studies illustrate how an iterative diagnostic and intervention process can provide actionable insights into the underlying causes of drift. We show how this framework can enable recovery of model performance to validation benchmarks across both temporal and cross-institutional deployment scenarios.

# Methods

## Overview of Statistical Human-in-the-Loop Workflow

The human-in-the-loop diagnostic and intervention cycle iterates over three steps until performance gaps are sufficiently mitigated or no further actionable sources of drift are identified (Figure 1). The first step is to apply the SHIFT procedure to identify subgroups, shift types, and variables most associated with observed performance degradation. Guided by SHIFT results, the second step is for the clinical AI team to identify the operational or clinical sources of drift, which may include chart review, feature auditing, and pipeline assessment. The third is to design targeted corrective actions. We describe each step below.

## Step 1: Statistical Testing

SHIFT is a hierarchical hypothesis testing framework to understand how different distribution shifts with respect to features $x$ and outcome $y$ contribute to performance decay, where the performance metric is defined by the user. In this work, we consider accuracy, positive predictive value (PPV), and negative predictive value (NPV). The first stage of SHIFT decomposes a distribution shift into two components: that due to a shift in the feature distribution $p(x)$ (covariate shift) and that due to a shift in the relationship between the outcome and features $p(y|x)$ (outcome shift). A performance decay may be chiefly explained by one of the two shifts or both; example causes for shifts of one or both these types are given in Table 1. In this first stage, SHIFT analyzes the variables in aggregate and tests the null hypothesis that there is no subgroup of minimum prevalence ($\varepsilon$) with a performance drop beyond a predefined tolerance ($\tau$) due to either shift type. This leads to one p-value checking for a deleterious covariate shift and another checking for a deleterious outcome shift. For the shift types that are detected, a second round of hypothesis testing aims to provide a more detailed explanation by checking for shifts of that type with respect to a specific variable or variable subgroup. Here, a p-value tests the null hypothesis that a specific variable (group) is a good explanation for the observed performance drop, where a p-value above the significance threshold means that the variable (group) is a potential candidate. In practice, SHIFT is typically run by grouping together related variables, because a shift with respect to a singular variable often fails to be a good explanation whereas a shift with respect to a group of related variables is more likely to be. In addition to the p-values from SHIFT, one can inspect the subgroups detected by the method to have large decay, where the feature importances of an auxilliary gradient boosted tree model quantify the importance of each variable to the subgroup’s construction. We also report what proportion of each domain falls within the identified degraded subgroup.

The significance level for SHIFT tests was $\alpha=0.05$. The minimum subgroup prevalence ($\varepsilon=0.05$) and performance-decay tolerance ($\tau=0.02$) were selected using clinical judgment regarding meaningful subgroup size and performance degradation. Detailed tests identified variable groups compatible with an explanation of the aggregate shift; failure to reject a candidate explanation was not interpreted as establishing causality.

| **Type of shift causing performance drop identified by SHIFT test** | **Covariate Shift Only** | **Outcome Shift Only** | **Covariate AND Outcome Shift** |
| --- | --- | --- | --- |
| **Examples that typically may cause this behavior** | • Changes in demographic makeup of population<br>• Changes in disease case distribution<br>• High rates of missingness | • Data measured on different scales<br>• Difference in outcome prevalence overall or within specific subpopulations<br>• Difference in outcome definition and/or ascertainment | • Differences in missingness<br>• Data measured on different scales<br>• Differences in inclusion/exclusion criteria<br>• Clinical workflow or practice pattern differences |
| **Root-cause analysis (RCA) strategies** | • In source versus target domains, compare the distributions of:<br>– Variables formally flagged by the SHIFT hypothesis test<br>– Variables with highest importance for identifying the poor-performing subgroup<br>– Variables correlated with any of the above variables (potentially requires collecting additional data)<br>• Particularly look out for data in the affected subgroup in the target domain that is poorly represented in the source domain | • Plot and compare outcome distribution in the flagged subgroup across source and target domains, especially with respect to SHIFT-flagged variables<br>• To understand why model predictions do not match observed outcome rates:<br>– Compute observation-level variable importance (e.g., Shapley values) for patients in the flagged subgroup in the target domain<br>– Conduct chart review of patients in the flagged subgroup in the target domain | • Apply RCA strategies for covariate shifts first; correct any identified issues before reassessing whether outcome shift persists<br>• If outcome shift remains after covariate issues are addressed, apply RCA strategies for outcome shift<br>• Consider root causes that may jointly explain both shift types, such as differences in inclusion/exclusion criteria or clinical workflows |
| | • Prioritize investigating data issues before attributing shift to true population differences | | |

***Table 1. Step 1 + 2;*** *Root-cause analysis (RCA) strategies guided by SHIFT outputs. Covariate/outcome shift identification informs how to approach data exploration and specific categories of root-causes to consider.*

| Root Cause of Identified Performance Drift | Examples | Suggested Mitigation Strategy to Discuss with Clinical AI Team |
|---|---|---|
| Missingness due to extraction issues | Poorly defined SQL queries miss a portion of lab values in extraction | Data extraction pipeline updates |
| Inclusion/exclusion criteria mismatch | Outpatient visits excluded during training, but tested on in the new domain | Data extraction pipeline updates |
| Missingness due to feature encoding/schema differences | Model trained on one-hot encoded ICD-9 codes and new domain uses ICD-10, causing certain diagnoses to be missing | Preprocessing updates for harmonization |
| Misspecified variable scales/units | Model trained on weight in kg; new domain records weight in lbs | Preprocessing updates |
| Outcome definition/ascertainment incongruency | Outcome defined by lab value threshold in training data, but ascertained via billing code in the new domain | Preprocessing and/or data extraction pipeline updates |
| Outcome prevalence difference overall | Original disease prevalence was 5%; new domain prevalence is 30% | Model recalibration |
| Outcome prevalence difference for specific subgroup | Patients with heart failure had significantly worse outcomes in the original domain, yielding 20% outcome prevalence—a new medication reduces comorbidities and outcome prevalence for those patients in the new domain is only 2% | Subgroup-targeted recalibration or potentially hybrid modelling including retraining |
| Feature relationship differences that impact overall patient population | Measurement protocol for a lab value has changed | Model recalibration; consider wholesale retraining depending on relevance of changed feature |
| Feature relationship differences that impact specific patient subgroup | A new glucometer protocol is adopted in the new domain that systematically reads higher for patients with poor peripheral circulation, altering the glucose–outcome relationship specifically for patients with peripheral vascular disease | Subgroup-targeted recalibration or potentially hybrid modelling including retraining |
| Significant differences in patient population yielding new clinical phenotypes unseen by model | Patients with diabetes make up only 3% of the original domain population, but 35% of the new domain | Subgroup-targeted hybrid modelling including retraining; consider wholesale retraining depending on size of affected subgroup |
| Clinical workflow or practice pattern differences yielding new clinical phenotypes unseen by model | Post-surgical care workflow, which affects the timing and frequency of lab draws, is different in the new domain, leading to differences in postoperative lab values relative to the original domain | Subgroup-targeted hybrid modelling including retraining; consider wholesale retraining depending on size of affected subgroup |

***Table 2. Step 3;*** *Recommended mitigation strategies to address performance drift based on an identified root cause. This structured approach enables clinicians and informaticians to tackle dataset shifts with a pragmatic workflow. We offer this as a starting point to guide productive discussions among clinical AI teams confronting dataset shifts that affect model performance.*

## Step 2: Root Cause –Analysis (RCA)

Following statistical identification of relevant shifts, the clinical AI team conducts root-cause analysis using the SHIFT-flagged variables, subgroups, and shift types. This human-in-the-loop step leverages domain expertise to interpret statistical findings in the context of real-world clinical operations. Table 1 outlines strategies for translating findings from SHIFT to RCA strategies, which may include data visualization, patient record review, examination of data extraction code, and consultation with clinical informaticians familiar with data workflows. Through this process, the team uncovers causes for the performance degradation, such as data collection pipeline issues, preprocessing errors, changes in clinical practice, and/or fundamental population differences.

## Step 3: Targeted Correction

Having determined the root causes of model degradation in specific subpopulations, the team can now determine whether the issues are addressable through non-model fixes and/or require a model update. The goal is to design targeted interventions that maximally preserve the original model’s behavior, minimizing risks of deleterious algorithmic updates, reducing revalidation needs, and improving long-term model stability. Table 2 outlines potential interventions based on the identified root –cause(s).

## Study Design

For the AKI case study, we evaluated a classifier previously developed at UCSF that predicts postoperative AKI risk among patients undergoing general surgery, using preoperative laboratory values, demographics, comorbidities, and procedure data from the electronic health record (EHR). The source domain is retrospective data through the end of 2023 (n=5,505) and the target domain corresponds to the prospective data setting starting January 2025.

For the SHIELD-RT case study, we assessed performance of System for High-Intensity Evaluation During Radiation Therapy (SHIELD-RT), a model using clinical variables to predict risk of acute care events during treatment.[23] Duke validation data served as the source domain and UCSF radiation therapy courses as the target domain.

To run SHIFT, variables were organized into clinically meaningful groups to support interpretation. Full feature lists and group assignments are provided in the Supplementary Appendix.

Performance differences between the original and corrected models were calculated in a paired fashion whenever possible. Confidence intervals were calculated using the percentile bootstrap.

To assess the benefit of diagnosing shifts and designing targeted interventions, we compare against the simpler approach of fully retraining the model from the target domain. Because these baseline comparators do not conduct any diagnostics (i.e., they do not run SHIFT or hypothesize root causes), the baseline comparators are retrained on the *uncorrected* data from the target domain. See the Appendix for details.

# Results

## Case Study I: Acute Kidney Injury (AKI)

AKI is among the most common of postoperative complications and associated with a myriad of complications including long-term renal dysfunction, longer length of post-op inpatient stay, increased hospital readmission rate, and greater mortality.[25,26] As such, it is important to determine which patients are at high risk and can benefit from preventative measures such as optimizing volume status and maintaining adequate hemodynamic status.[27] We evaluated a classifier previously developed at UCSF that predicts postoperative AKI risk among patients undergoing general surgery, using preoperative laboratory values, demographics, comorbidities, and procedure data from the electronic health record (EHR).[30]

Original vs New Domain: The model was previously trained on 6,000 surgeries (AKI prevalence=9.0%) and validated on a held-out retrospective cohort of 5,505 surgeries (prevalence=10.0%) with accuracy of 0.884, positive predictive value (PPV) of 0.396, and negative predictive value (NPV) of 0.959. However, when the silent prospective study for the model started at UCSF in January 2025, the model’s performance as measured within the first month (n=1,108, prevalence=7.3%) declined, with accuracy decreasing to 0.829 and PPV decreasing from 0.132. Negative predictive value (NPV) remained stable at 0.955. This prompted the application of this statistical human-in-the-loop framework, whose results are summarized in Figure 2A.

**Round 1:** SHIFT identified both a covariate shift affecting accuracy, spanning all feature groups, and an outcome shift affecting PPV, driven mostly by lab- and vital-related features in the January 2025 cohort (Figure 2A). The covariate-shift subgroup encompassed 85% of the prospective target data and 8% of the retrospective source data, suggesting a broad discrepancy in feature distributions between retrospective and prospective settings. Following the RCA strategy for covariate shift, we compared feature distributions across domains and identified high rates of missingness in 17 of the 30 model variables in the prospective cohort (Figure 2B). This prompted an investigation of the data extraction pipeline by the clinical AI team, which revealed that the prospective data extraction workflow was misspecified. Thus, the targeted correction was to update the data-pulling pipeline. The model was then re-evaluated in the subsequent February 2025 prospective cohort (n=1,097, prevalence=10.6%) where performance improved substantially, with accuracy increasing to 0.872 and PPV increasing to 0.278.

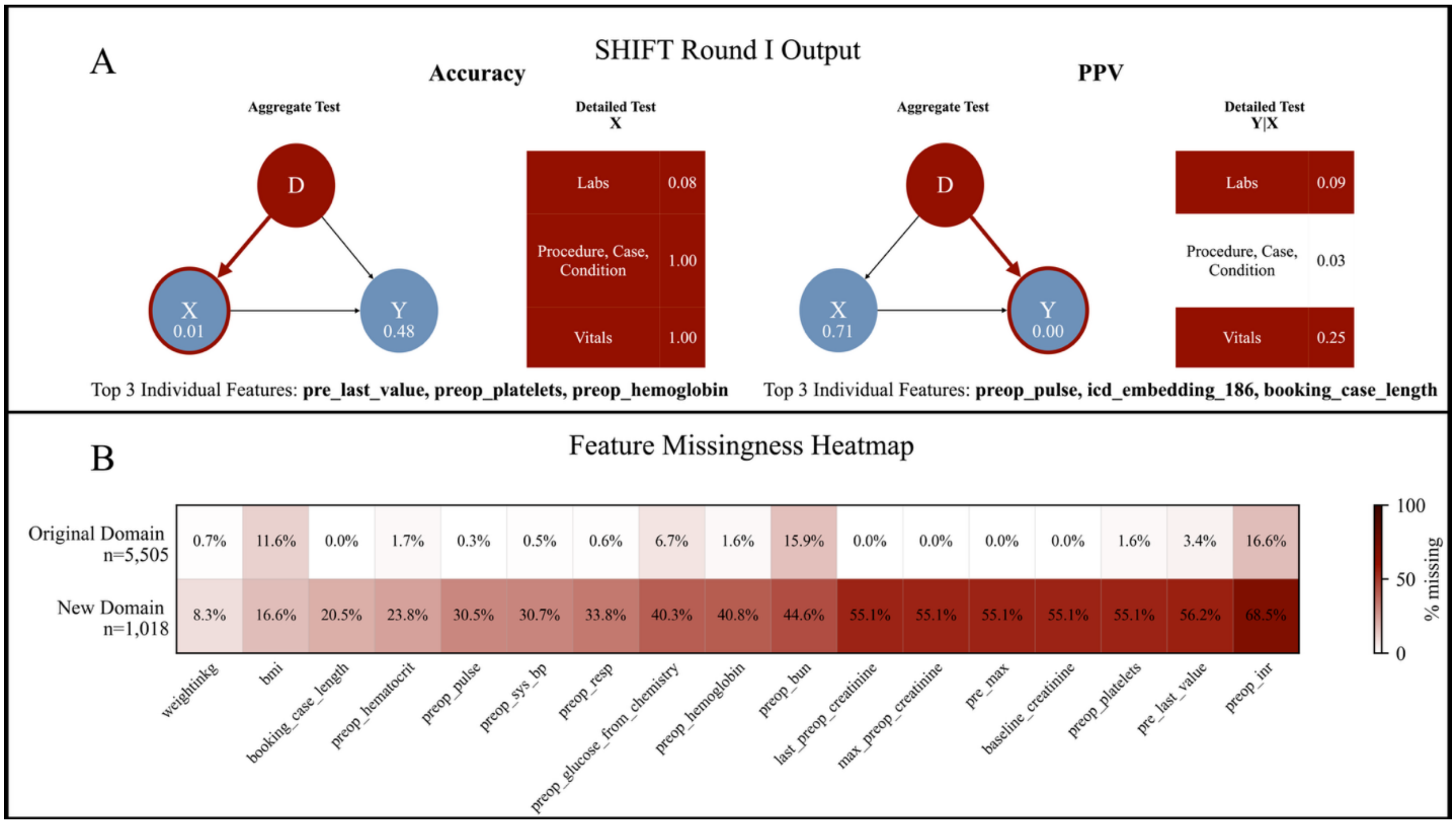

***Figure 2. A)*** *SHIFT results on January cohort of prospective deployment for the AKI model. P-values less than 0.05 for the aggregate test indicate the identified shift, highlighted in red. Detailed tests for prespecified feature groups were triggered based on the outcome of the aggregate test, and p-values greater than 0.05 indicate that the group offers a potential explanation of the overall data shift, highlighted in red. SHIFT identified a covariate shift affecting accuracy ($p=0.01$) spanning labs ($p=0.08$), procedure/case/condition ($p=1.00$), and vitals ($p=1.00$), as well as an outcome shift affecting PPV ($p=0.00$) due to differences in the relationships between lab- ($p=0.09$) and vital-related ($p=0.25$) variables and AKI development. Specific individual features driving degraded subgroup membership include the most recent preoperative creatinine value, preoperative platelet count, and preoperative hemoglobin levels for accuracy, and preoperative pulse, a specific diagnosis-related variable, and anticipated procedure length for PPV.* ***B)*** *Comparison of percent missing across 17/30 AKI model variables between retrospective validation (original domain) data and prospective (new domain) cohort. New domain data exhibits high rates of missingness where the source data does not.*

**Round 2:** When SHIFT was rerun, it no longer identified subgroups as having significantly degraded accuracy but it identified a small subgroup with lower PPV and attributed this to an outcome shift. This subgroup accounted for 57% of all observations with positive model predictions, where only 1 of 31 of these patients developed AKI. That is, the patients predicted to be at high risk had substantially lower risk than expected. Applying the RCA strategy for outcome shifts, we conducted chart review of the 31 patients to understand why model predictions did not match observed outcome rates, as the flagged variables did not have a significant distribution shift. Chart review ultimately revealed that 21 of the 31 patients should have actually been excluded but were not previously specified. This encompassed cases such as surgeries performed in the intensive care unit, patients with active AKI at the time of surgery, patients undergoing multiple surgeries in close succession such that AKI attribution was ambiguous, and patients without a valid follow-up outcome label. Concluding that the remaining PPV degradation was largely driven by a mismatch between the intended exclusion/inclusion criteria and the one implemented in the data pipeline, the data extraction pipeline was further updated to enforce the model’s intended eligibility criteria at inference time. This led to performance of the AKI model to be fully restored across reported metrics in the February cohort.

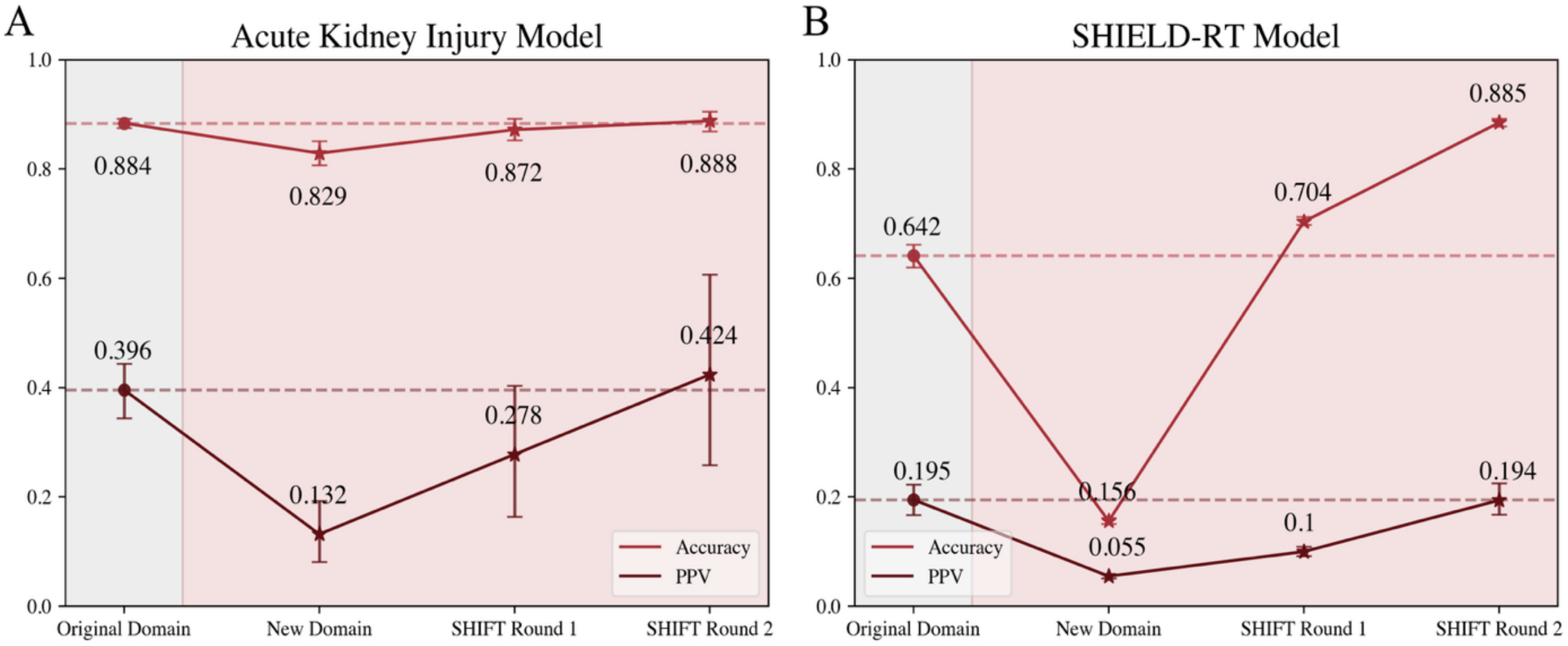

***Figure 3.*** *How performance changed with human-in-the-loop diagnostics and corrections for* ***A) AKI model*** *and* ***B) SHIELD-RT model****. In the AKI study (A), original domain corresponds to retrospective UCSF validation, and new domain is prospective silent study cohorts at UCSF from January and February. In the SHIELD-RT study (B) original domain corresponds to validation data from Duke – the institution at which the model was trained – and the new domain is data from UCSF. NPV is omitted for both cases since it remained stable throughout.*

## Case Study II: The SHIELD-RT Model

As reported in prior works, 10-20% of patients undergoing radiation therapy (RT) or chemoradiation therapy experience side effects sufficiently severe to require acute care, in the form of emergency visits or hospitalization.[28,29] To address this, SHIELD-RT was previously developed on nearly 1,000 pre-treatment clinical EHR variables at Duke University to predict risk of acute care events during treatment.[23] This model was validated in a RCT at Duke, where it reduced acute care event rates by 45% and RT-associated costs by almost 50%.[24] The model is now being evaluated across multiple US healthcare institutions for its external generalizability. Here, we focus on its adoption at UCSF and show how a statistical human-in-the-loop framework helped close the performance gap between the original Duke population and the target UCSF population .

Original vs New Domain: This version of SHIELD-RT was validated on a held-out set of 2,033 courses (prevalence=10.3%) at Duke, where its accuracy was 0.642 and PPV was 0.194. At UCSF, the performance declined substantially, with an accuracy of 0.156 and PPV of 0.055. Negative predictive value remained stable (0.963 at Duke versus 0.989 at UCSF).

**Round 1:** SHIFT identified an outcome shift affecting both accuracy and PPV, with implicated patient subgroups driven by feature groups related primarily to treatment plan characteristics and prior healthcare utilization (Figure 4A). The subgroup associated with degraded accuracy comprised 27% of the Duke validation cohort and 54% of the UCSF cohort. Specifically within this subgroup, accuracy declined drastically from 0.841 at Duke to 0.063 at UCSF. The three features contributing most strongly to the identified shift were number of planned radiation fractions, total planned radiation dose, and time elapsed since the most recent emergency department encounter. Notably, the acute care event rate within this subgroup was similar across institutions (4.1% at Duke and 2.9% at UCSF), suggesting that the degradation was not explained simply by a difference in subgroup outcome prevalence. A similar pattern was observed for the subgroup associated with reduced PPV, in which PPV decreased from 0.118 to 0.043 and the same three features were prominent contributors.

Following the RCA strategies for outcome shift, we examined the distributions and preprocessing of the highlighted variables. This investigation identified two correctable data-processing problems. First, planned radiation dose–a key treatment plan features–was recorded in centiGray in the UCSF data, whereas the Duke-trained model expected dose in Gray. Second, several laboratory and vital sign features were missing due to extraction issues in the UCSF pipeline. Thus the model infrastructure team updated the data pull and processing at UCSF. After these corrections, performance improved substantially, with accuracy increasing to 0.704 and PPV increasing to 0.10.

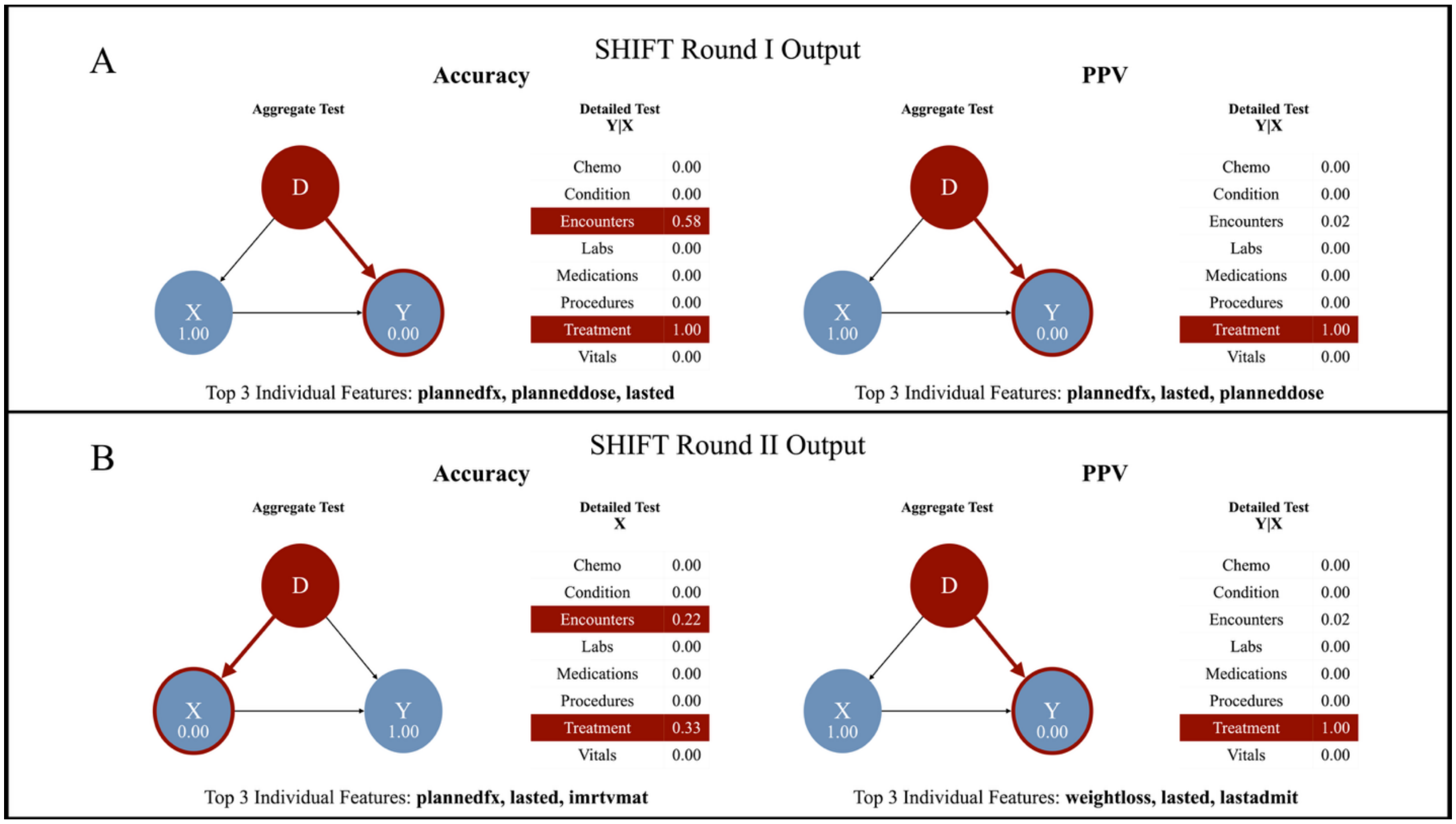

***Figure 4.*** *SHIFT results on UCSF data for the SHIELD-RT model. P-values less than 0.05 for the aggregate test indicate the identified shift, highlighted in red. Detailed tests for prespecified feature groups were triggered based on the outcome of the aggregate test, and p-values greater than 0.05 indicate that the group offers a potential explanation of the overall data shift, highlighted in red.* ***A) SHIFT Round I*** *identified an outcome shift affecting both accuracy* ($p=0.00$) *and PPV* ($p=0.00$)*, explained by encounter- (accuracy* $p=0.58$*) and treatment-plan-related (accuracy* $p=1.00$*, PPV* $p=1.00$*) variable groups. Specific individual features driving degraded subgroup membership include planned number of radiation fractions, planned total radiation dose, and days since last emergency department visit.* ***B) SHIFT Round II*** *identified a covariate shift affecting accuracy* ($p=0.00$) *and an outcome shift affecting PPV* ($p=0.00$)*,*

*explained mostly by encounter-(accuracy $p=0.22$) and treatment-plan-related (accuracy $p=0.33$, PPV $p=1.00$) variable groups. Specific individual features driving degraded accuracy subgroup membership include planned number of radiation fractions, planned total radiation dose, and days since last emergency department visit; those driving degraded PPV subgroup membership include recent weightloss, days since last ED visit, and days since last hospitalization.*

**Round 2:** On reassessment, SHIFT continued to identify residual subgroup-level degradation, including a covariate shift affecting accuracy in a subgroup comprising 21% of the Duke cohort and 34% of the UCSF cohort exhibiting a within-group drop from 0.745 to 0.182, as well as a remaining outcome shift affecting PPV (Figure 4B). The subgroup most affected by the covariate shift was composed primarily of patients that had overwhelmingly missing labs and vitals, even after pipeline corrections, and patients lacking prior acute care utilization history at UCSF. Following the RCA strategies for covariate shifts, the clinical AI team reviewed the remaining SHIFT-flagged features and concluded these shifts reflected true institutional differences, rather than correctable data errors. In particular, the differences in emergency department utilization rates may indeed reflect distinct patterns of care delivery and care capture across Durham and San Francisco: while Duke is a dominant care provider in Durham, patients in SF can and often do seek care across multiple health systems. Furthermore, patients often come to UCSF specifically for their cancer treatment journey, so these patients would indeed be unlikely to have prior labs or vitals recorded in the UCSF EHR. Finally, treatment planning practices differed across institutions, with UCSF showing a narrower distribution of total planned radiation dose and fewer planned fractions than Duke.

Together, these findings indicated that the remaining degradation was driven by clinical workflow and practice pattern differences, root causes that are not directly remediable through further data correction. Consequently, our team designed a targeted modeling strategy intended to preserve the extensively validated Duke model outside the PPV-affected subgroup. In particular, at inference time, patients belonging to the shifted subgroup were scored using a new model trained on UCSF data, whereas patients outside of this subgroup used the original externally- and RCT-validated Duke model. This led to performance gaps in both accuracy and PPV to completely close, and even exceeded Duke validation benchmarks (Figure 3B).

## Comparison with Direct Model Retraining without Error Diagnosis

Here we compare the strategy of using SHIFT to diagnose and guide corrective actions versus the popular practice of directly retraining the full model on data from the target domain without model diagnosis. While our primary metric in this section is performance, we will additionally discuss the risks incurred in practice when teams fully update a model.

For the AKI case study, the counterfactual strategy in response to temporal performance degradation would likely have been to retrain a new model using the January cohort and evaluate this model on the subsequent February cohort. To evaluate this strategy, we refitted and evaluated the model on the available data, undoing as many SHIFT data corrections as possible. This reconstructed counterfactual strategy did not lead to significantly better performance (Table 3) and instead substantially lowered PPV (32% vs 42%), though this difference is not statistically significant. Furthermore, beyond comparisons of model performance, model retraining introduces additional risks in practice. The original AKI model had already gone through UCSF’s AI governance approval process and full retraining of the model may have needed another in-depth review, which would have led to additional burden to the hospital system. In contrast, the corrections identified by using SHIFT were fully transparent and would not have required re-assessment from the AI governance team.

For the SHIELD-RT case study, the counterfactual strategy in response to the cross-institutional performance degradation was to fully retrain the model on training data from the target domain (UCSF) without first diagnosing its underlying causes, and then evaluating it on the corresponding uncorrected testing data. We compared this strategy to the SHIFT-guided approach, which corrected data-processing errors and updated the model only for a small subgroup of patients. While overall performance was nearly identical (Table 3), stratification by the original SHIFT-identified subgroup revealed differences that were obscured by aggregate performance (Fig 5). Our diagnosis-guided strategy had higher point estimates outside that subgroup for accuracy (0.804 versus 0.785), PPV (0.326 versus 0.296), and NPV (0.975 versus 0.967). Additional subgroup analyses are provided in the Supplementary Appendix. Beyond model performance comparisons, the critical aspect is that SHIELD-RT had already been previously validated to improve patient outcomes in an RCT.[24] As such, subgroups that do not receive predictions from the original model would lack such RCT-level evidence.

| | | Accuracy | PPV | NPV |
|---|---|---|---|---|
| **AKI** | SHIFT-guided revision | 0.888 [0.869, 0.905] | 0.424 [0.258, 0.607] | 0.903 [0.885, 0.919] |
| | Fully-retrained Model | 0.872 [0.852, 0.891] | 0.318 [0.213, 0.427] | 0.907 [0.889, 0.925] |
| **SHIELD-RT** | SHIFT-guided revision | 0.885 [0.878, 0.892] | 0.194 [0.168, 0.225] | 0.965 [0.961, 0.970] |
| | Fully-retrained Model | 0.886 [0.879, 0.893] | 0.199 [0.173, 0.228] | 0.966 [0.961, 0.970] |

**Table 3.** For each case study, the SHIFT-guided revisions were compared against the baseline strategy of directly retraining the full model on data from the target domain without conducting any performance diagnosis. 95% confidence intervals are shown in parentheses.

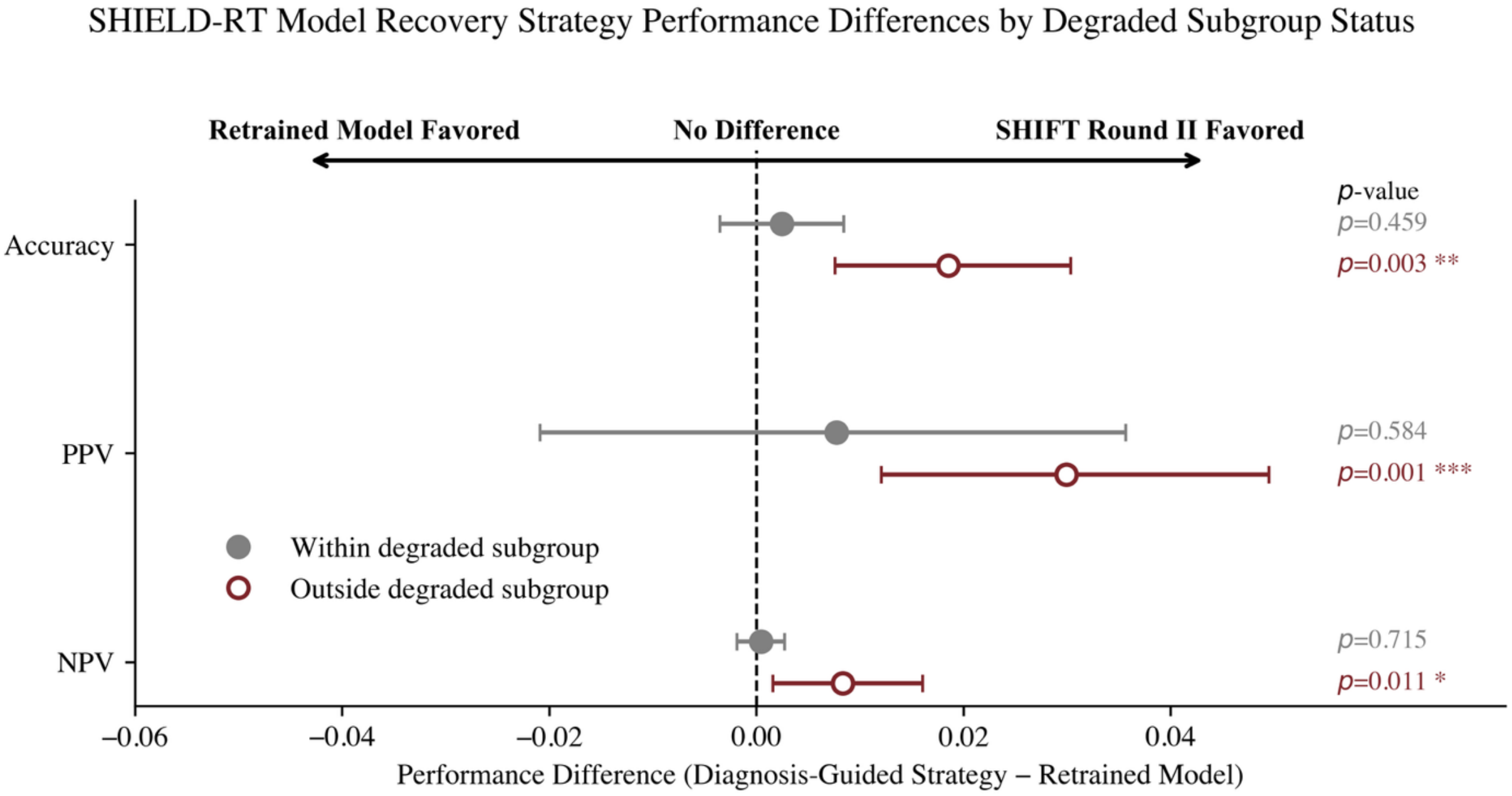

***Figure 5.*** *Differences in accuracy, positive predictive value (PPV), and negative predictive value (NPV) between our diagnosis-guided strategy and the fully-retrained model baseline are shown for patients within and outside the subgroup identified by SHIFT. Points represent the estimated performance difference, and horizontal error bars represent 95% confidence intervals. Positive values favor SHIFT-guided revision, and the dashed vertical line at zero indicates no difference in performance. P-values for PPV and NPV were calculated using paired permutation tests.* *$p < 0.05$, **$p < 0.01$, *and* ***$p < 0.001$.

## Discussion

We introduce an iterative three-step human-in-the-loop process for diagnosing and correcting performance decay of ML models: (i) a statistical procedure first identifies subgroups, types of shifts, and variables that are most likely to have contributed to the performance decay, (ii) a expert-driven root cause analysis procedure that is guided by these statistical findings, and (iii) implementation of targeted corrective actions that minimize unintended side effects and preserve model behavior as much as possible. Across two case studies, this approach supported recovery of model performance while preserving validated model behavior where possible.

The two case studies further show that similar outward manifestations of drift can arise from distinct underlying causes. In the AKI model, performance degradation was driven by prospective data extraction failures and inclusion of patients outside the model’s intended use criteria. This was found through two rounds, where the first round identified a broad covariate shift attributable to a correctable data pipeline problem and the second round found a much smaller subgroup experiencing an outcome-shift that could be feasibly diagnosed through focused chart review. In the SHIELD-RT model, initial degradation reflected correctable preprocessing problems and the second round revealed persistent residual drift that was attributable to cross-institution differences in care patterns and treatment practice. Together, these examples illustrate that performance drift is a heterogeneous phenomenon and that effective response depends on distinguishing fixable data and workflow problems from true population differences.

The comparison with model retraining further illustrates the value of diagnosis beyond predictive performance alone. In both case studies, retraining directly on data from the deployment environment provided no appreciable aggregate performance advantage over the diagnosis-guided interventions. Importantly, however, comparable performance does not imply that the two approaches are equivalent from a model maintenance perspective. Retraining can recover predictive performance without resolving whether the observed degradation reflects a problem with the model, the data pipeline, or the deployment environment. By contrast, the diagnostic process provides evidence to guide the scope of intervention while avoiding unnecessary model modification or adaptation to correctable data artifacts. The SHIELD-RT subgroup analysis further supports this distinction: despite similar aggregate performance, the diagnosis-guided strategy achieved modestly higher accuracy and PPV outside the identified subgroup while performing similarly within it. Together, these findings suggest that understanding the source and distribution of performance degradation provides value beyond that captured by aggregate predictive performance alone.

More broadly, this work highlights the importance of combining statistical evidence with multidisciplinary interpretation. Statistical methods can localize the subgroups, variables, and shift types most associated with degraded performance, but clinicians and informaticians together are essential for determining whether those signals reflect data quality issues, workflow mismatches, or real differences in the target population. By structuring that process, our framework provides a practical approach for diagnosing drift in real-world deployment settings and for selecting interventions that are proportionate, interpretable, and operationally feasible.

This work has several limitations. First, our case studies focus on two clinical prediction models in tabular EHR data limited to 30 variables; further validation is needed across larger models, and a broader range of model types, clinical domains, and data modalities. Second, the statistical diagnostics in SHIFT are constrained by the completeness of available data: root causes involving unmeasured variables cannot be statistically flagged and can only be uncovered through the human-in-the-loop investigation step, which is itself dependent on the availability and diligence of domain experts. Third, the choice of subgroup prevalence and performance-decay tolerance thresholds ($\epsilon$, $\tau$) involves a degree of clinical judgment that may not generalize across settings, and different threshold choices could lead to different diagnostic conclusions. Finally, while our framework substantially reduced the need for full model retraining, the targeted interventions we applied (e.g., pipeline corrections, subgroup-specific models) still required iterative rounds of testing and expert review, and the total time and resource cost of this iterative process relative to a single retraining step was not formally evaluated.

As clinical AI systems move into broader prospective and cross-institutional use, methods for post-development diagnosis and maintenance will become increasingly important. Our results support an iterative, subgroup-aware approach in which the source and extent of performance degradation are investigated before model modification is undertaken. Across both case studies, diagnosis-guided interventions achieved performance comparable to conventional retraining while providing actionable information about whether and where model adaptation was warranted. Such approaches may reduce unnecessary model redevelopment, preserve previously validated model behavior where appropriate, and support more targeted maintenance of clinical AI systems in changing deployment environments. Future work should evaluate this framework across additional models and deployment settings and examine how subgroup-level drift diagnostics can be incorporated into routine monitoring workflows.

## Acknowledgments

This work was funded through a Patient Centered Outcomes Research Institute® (PCORI®) Award (ME-2022C125619). The views presented in this work are solely the responsibility of the author(s) and do not necessarily represent the views of the PCORI®, its Board of Governors, or Methodology Committee.

## References

1. Rockenschaub P, Hilbert A, Kossen T, et al. The impact of multi-institution datasets on the generalizability of machine learning prediction models in the ICU. Crit Care Med 2024;52:1710-1721. DOI: 10.1097/CCM.0000000000006359.

2. Yang J, Soltan AAS, Clifton DA. Machine learning generalizability across healthcare settings: Insights from multi-site COVID-19 screening. NPJ Digit Med 2022;5:69. DOI: 10.1038/s41746-022-00614-9.

3. Barak-Corren Y, Chaudhari P, Perniciaro J, Waltzman M, Fine AM, Reis BY. Prediction across healthcare settings: A case study in predicting emergency department disposition. NPJ Digit Med 2021;4:169. DOI: 10.1038/s41746-021-00537-x.

4. Guo LL, Pfohl SR, Fries J, et al. Systematic review of approaches to preserve machine learning performance in the presence of temporal dataset shift in clinical medicine. Appl Clin Inform 2021;12:808-815. DOI: 10.1055/s-0041-1735184.

5. Wong A, Otles E, Donnelly JP, et al. External validation of a widely implemented proprietary sepsis prediction model in hospitalized patients. JAMA Intern Med 2021;181:1065. DOI: 10.1001/jamainternmed.2021.2626.

6. De Hond AAH, Kant IMJ, Fornasa M, et al. Predicting readmission or death after discharge from the icu: External validation and retraining of a machine learning model. Crit Care Med 2023;51:291-300. DOI: 10.1097/CCM.0000000000005758.

7. Williams E, Sinha T, Lyttle M, Kanagasingam Y. Optimising retraining frequency for a paediatric emergency department admission prediction model: Development and temporal validation using real-world data. Emerg Med Australas 2026;38:e70271. DOI: 10.1111/1742-6723.70271.

8. Wong A, Currey D, Schwinne M, et al. Multicenter prospective validation of an updated proprietary sepsis prediction model. JAMA Netw Open 2026;9:e260181. DOI: 10.1001/jamanetworkopen.2026.0181.

9. Yang Y, Zhang H, Katabi D, Ghassemi M. Change is hard: A closer look at subpopulation shift. arXiv. 2023. DOI: 10.48550/arXiv.2302.12254.

10. Davis SE, Greevy RA, Lasko TA, Walsh CG, Matheny ME. Comparison of prediction model performance updating protocols: Using a data-driven testing procedure to guide updating. AMIA Annu Symp Proc 2019;2019:1002-1010.

11. Vergouwe Y, Nieboer D, Oostenbrink R, et al. A closed testing procedure to select an appropriate method for updating prediction models. Stat Med 2017;36:4529-4539. DOI: 10.1002/sim.7179.

12. Guan H, Bates D, Zhou L. Keeping medical ai healthy and trustworthy: A review of detection and correction methods for system degradation. IEEE Trans Biomed Eng 2025:1-16. DOI: 10.1109/TBME.2025.3642706.

13. Feng J, Phillips RV, Malenica I, et al. Clinical artificial intelligence quality improvement: Towards continual monitoring and updating of AI algorithms in healthcare. NPJ Digit Med 2022;5:1-9.

14. Finlayson SG, Subbaswamy A, Singh K, et al. The clinician and dataset shift in artificial intelligence. N Engl J Med 2021;385:283-286. DOI: 10.1056/NEJMc2104626.

15. Cai TT, Namkoong H, Yadlowsky S. Diagnosing model performance under distribution shift. arXiv. 2023. DOI: 10.48550/arXiv.2303.02011.

16. Eyuboglu S, Varma M, Saab K, et al. Domino: Discovering systematic errors with cross-modal embeddings. arXiv. 2022. DOI: 10.48550/ARXIV.2203.14960.

17. Singh H, Xia F, Gossmann A, Chuang A, Hong JC, Feng J. “Who experiences large model decay and why?” A hierarchical framework for diagnosing heterogeneous performance drift. In: Forty-second international conference on machine learning. 2025.

18. Rabanser S, Günnemann S, Lipton ZC. Failing loudly: An empirical study of methods for detecting dataset shift. arXiv. 2019. DOI: 10.48550/arXiv.1810.11953.

19. d’ Eon G, d’ Eon J, Wright JR, Leyton-Brown K. The spotlight: A general method for discovering systematic errors in deep learning models. arXiv. 2021. DOI: 10.48550/arXiv.2107.00758.

20. Kulinski S, Bagchi S, Inouye DI. Feature shift detection: Localizing which features have shifted via conditional distribution tests. arXiv. 2021. DOI: 10.48550/arXiv.2107.06929.

21. Feng J, Kothari A, Vossler P, et al. Human-AI co-design for clinical prediction models. NPJ Digit Med 2026:1-11.

22. Zamirpour S, Hubbard AE, Feng J, Butte AJ, Pirracchio R, Bishara A. Development of a machine learning model of postoperative acute kidney injury using non-invasive time-sensitive intraoperative predictors. Bioengineering 2023;10:932. DOI: 10.3390/bioengineering10080932.

23. Hong JC, Niedzwiecki D, Palta M, Tenenbaum JD. Predicting emergency visits and hospital admissions during radiation and chemoradiation: An internally validated pretreatment machine learning algorithm. JCO Clin Cancer Inform 2018;2:1-11. DOI: 10.1200/CCI.18.00037.

24. Hong JC, Eclov NCW, Dalal NH, et al. System for high-intensity evaluation during radiation therapy (SHIELD-RT): A prospective randomized study of machine learning-directed clinical evaluations during radiation and chemoradiation. J Clin Oncol 2020;38:3652-3661. DOI: 10.1200/JCO.20.01688.

25. Zarbock A, Weiss R, Albert F, et al. Epidemiology of surgery associated acute kidney injury (Epis-aki): A prospective international observational multi-center clinical study. Intensive Care Med 2023;49:1441-1455. DOI: 10.1007/s00134-023-07169-7.

26. Gameiro J, Branco T, Lopes JA. Artificial intelligence in acute kidney injury risk prediction. J Clin Med Res 2020;9.

27. Lameire N, Van Biesen W, Hoste E, Vanholder R. The prevention of acute kidney injury: An in-depth narrative review Part 1: Volume resuscitation and avoidance of drug- and nephrotoxin-induced AKI. Clin Kidney J 2008;1:392-402. DOI: 10.1093/ndtplus/sfn162.

28. Jairam V, Lee V, Park HS, et al. Treatment-related complications of systemic therapy and radiotherapy. JAMA Oncol 2019;5:1028. DOI: 10.1001/jamaoncol.2019.0086.

29. Waddle MR, Chen RC, Arastu NH, et al. Unanticipated hospital admissions during or soon after radiation therapy: Incidence and predictive factors. Pract Radiat Oncol 2015;5:e245-e253. DOI: 10.1016/j.prro.2014.08.004.

30. Holt M, Feng J, Elia M, et al. Silent Prospective Validation of a Model for Acute Kidney Injury Prediction. Preprint.

31. Singh, Harvineet, Fan Xia, Adarsh Subbaswamy, Alexej Gossmann, and Jean Feng. 2024. “A Hierarchical Decomposition for Explaining ML Performance Discrepancies.” In *The Thirty-Eighth Annual Conference on Neural Information Processing Systems*.

# Appendix

Table 1: Feature Groupings for AKI Model

| variable name | group |
| --- | --- |
| max_preop_creatinine | Labs |
| pre_last_value | Labs |
| pre_max | Labs |
| preop_bun | Labs |
| preop_glucose_from_chemistry | Labs |
| preop_hemoglobin | Labs |
| preop_pulse | Labs |
| baseline_creatinine | Labs |
| preop_inr | Labs |
| last_preop_creatinine | Labs |
| preop_hematocrit | Labs |
| preop_platelets | Labs |
| booking_case_length | Procedure, Case, Condition |
| procedure_embedding_148 | Procedure, Case, Condition |
| sched_surgical_service_Genito Urology | Procedure, Case, Condition |
| procedure_embedding_316 | Procedure, Case, Condition |
| procedure_embedding_171 | Procedure, Case, Condition |
| procedure_embedding_28 | Procedure, Case, Condition |
| icd_embedding_186 | Procedure, Case, Condition |
| procedure_embedding_386 | Procedure, Case, Condition |
| sched_surgical_service_Neurological Surgery | Procedure, Case, Condition |
| procedure_embedding_393 | Procedure, Case, Condition |
| icd_embedding_46 | Procedure, Case, Condition |
| procedure_embedding_48 | Procedure, Case, Condition |
| procedure_embedding_76 | Procedure, Case, Condition |
| weightinkg | Vitals |
| preop_resp | Vitals |
| preop_sys_bp | Vitals |
| bmi | Vitals |
| age | Vitals |

Table 2: Feature Groupings for SHIELD-RT Model

| variable name | group |
|---|---|
| planneddose | treatment |
| plannedfx | treatment |
| imrtvmat | treatment |
| coursedx_Malignant.neoplasm.of.breast | treatment |
| coursesub_Malignant.Neoplasms.Of.Breast | treatment |
| coursesub_Malignant.Neoplasms.Of.Digestive.Organs | treatment |
| lastadmit | encounters |
| numyearadmit | encounters |
| lasted | encounters |
| numyeared | encounters |
| rec_Antineoplastic.Agents..Alkylating.x | chemo |
| Malnutrition | condition |
| cur_Antipsychotic.Agents | medication |
| cur_Dopamine.Antagonists | medication |
| cur_Laxatives | medication |
| ALB | lab |
| BUN | lab |
| GLUCOSE | lab |
| INR | lab |
| MG | lab |
| MCHC | lab |
| U.RBC | lab |
| WBCUA | lab |
| cpt_DX.MAMMO.INCL.CAD.UNI | proc |
| cpt_ECHOCARD.IMAGE.DOC.2D.COMPLETE | proc |
| cpt_HOSP.DISCH.DAY.MGMT...30.MIN.1 | proc |
| cpt_LARYNGOSCOPY.FLEXIBLE.DIAGNOSTIC | proc |
| cpt_PR.IV.INF.HYDRAT.ADD.HR | proc |
| weightloss | vitals |
| maxpain | vitals |

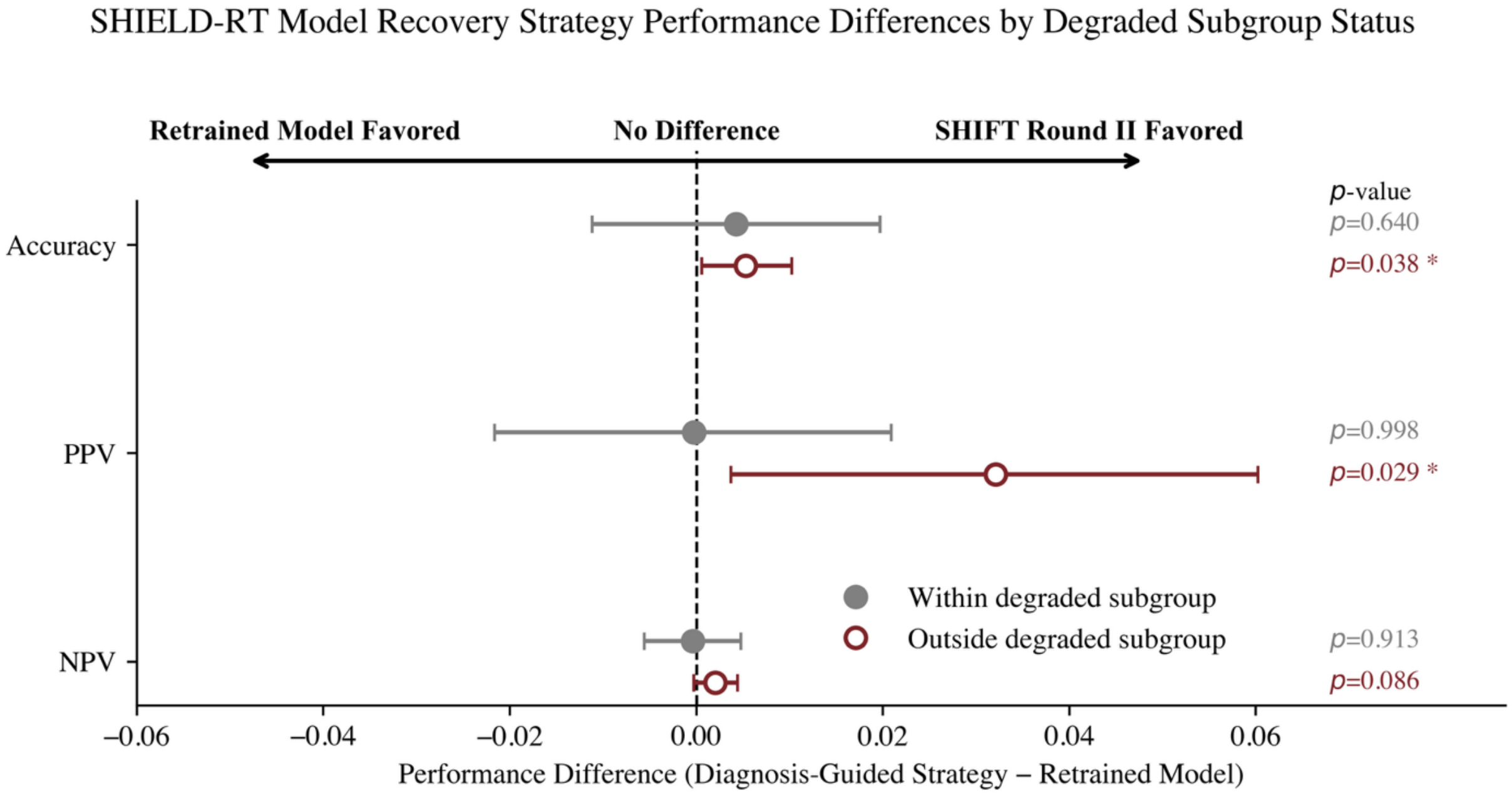

**Supplementary Figure 1.** Differences in accuracy, positive predictive value (PPV), and negative predictive value (NPV) between our diagnosis-guided strategy and the retrained model are shown for patients within and outside the degraded PPV subgroup identified in the second round of SHIFT. Points represent the estimated performance difference (diagnosis-guided strategy − retrained model), and horizontal error bars represent 95% confidence intervals derived from paired course-level bootstrap resampling. Positive values favor the diagnosis-guided strategy, negative values favor the retrained model, and the dashed vertical line at zero indicates no difference in performance. P-values for accuracy were calculated using McNemar’s test, while P-values for PPV and NPV were calculated using paired permutation tests. *$p < 0.05$, **$p < 0.01$, and ***$p < 0.001$.

# Appendix

## Baseline of Full model retraining

Below, we describe how baseline comparators were implemented, in which the model was fully retrained without any performance gap diagnosis.

### AKI Retraining Baseline

A benchmark model was trained using the January prospective cohort (n=1,108) as originally available, before the SHIFT-guided corrections. The benchmark was evaluated on the subsequent February cohort after correction of the extraction issues identified in Round 1 but before application of the eligibility exclusions identified in Round 2. The final diagnosis-guided strategy retained the original model and incorporated both extraction corrections and eligibility exclusions. Because these strategies were evaluated on different eligibility populations, their reported performance estimates were not treated as a paired comparison on identical observations.

### SHIELD-RT Hybrid Modeling and Retraining Baseline

The SHIELD-RT intervention combined data-processing corrections with a hybrid modeling strategy that applied a locally trained model within a SHIFT-identified subgroup and retained the original Duke model elsewhere. We randomly divided the corrected UCSF radiation therapy courses into equal training and test partitions. A local gradient-boosting classifier was trained on the training partition using 100 estimators, a maximum tree depth of 3, and sigmoid probability calibration with five-fold cross-validation. At inference, test courses were scored using either the UCSF-trained model or the original Duke model; the diagnostic findings motivating this model-assignment rule are described in Results.

For the direct-retraining benchmark, a separate model with the same training configuration was fitted using the same training courses but their original, uncorrected feature data. The benchmark model was applied to all corresponding test courses using uncorrected features. This comparison evaluated the complete diagnosis-guided strategy against direct retraining without prior correction.